\documentclass[conference,letterpaper]{IEEEtran}
\usepackage[T1]{fontenc}
\usepackage{cite}
\usepackage{amsmath,amssymb,amsfonts}
\usepackage{graphicx}
\usepackage{booktabs,tabularx,array}
\usepackage{textcomp}
\usepackage{xcolor}
\usepackage{url}
\usepackage[hidelinks]{hyperref}
\newcommand{\scite}[1]{\textsuperscript{\cite{#1}}}

\newcommand{\R}{\mathbb{R}}
\renewcommand{\figurename}{Figure}
\renewcommand{\tablename}{Table}
\renewcommand{\thetable}{\arabic{table}}
\DeclareMathOperator{\Resolve}{Resolve}

\DeclareMathOperator{\Norm}{Norm}
\hypersetup{pdftitle={ESM-VLA: Event-Linked Spatial Memory for Hierarchical Robot Manipulation in Simulation},pdfsubject={Event-linked spatial memory and historical target grounding in simulation},pdfkeywords={vision-language-action; spatial memory; event-conditioned retrieval; reference binding; robot manipulation; simulation}}

\newcommand{\CodeLinkHighlight}{\par\smallskip\begingroup\centering\small\color{blue}\bfseries\urlstyle{same}Code and Reproducibility Artifacts (MIT License)\par\href{https://github.com/HannahHuanLIU/ESM-VLA}{\nolinkurl{https://github.com/HannahHuanLIU/ESM-VLA}}\par\endgroup\smallskip}
\newcommand{\CodeAvailability}{Project code and minimal recorded result projections are available under the MIT License at {\color{blue}\bfseries\urlstyle{same}\href{https://github.com/HannahHuanLIU/ESM-VLA}{\nolinkurl{https://github.com/HannahHuanLIU/ESM-VLA}}}. The release excludes demonstration arrays and model checkpoints.}
\hypersetup{pdfauthor={Huan Liu, Yuxiao Li, Xueer Wang}}
\title{ESM-VLA: Event-Linked Spatial Memory for Hierarchical Robot Manipulation in Simulation}
\author{\IEEEauthorblockN{Huan Liu\textsuperscript{*}, Yuxiao Li, and Xueer Wang}
\IEEEauthorblockA{\textit{Institute of Data Science and Intelligent Decision-making,}\\
\textit{School of Management Science and Real Estate, Chongqing University,}\\
Chongqing, 400044, China}
\IEEEauthorblockA{Huan Liu is also with \textit{Zhilian Liyuan (Chongqing) Technology Co., Ltd., Chongqing, China.}}
\IEEEauthorblockA{\textsuperscript{*}Corresponding author: liuhuan2021@cqu.edu.cn\\
Yuxiao Li: 20244757@stu.cqu.edu.cn; Xueer Wang: 202603021001@stu.cqu.edu.cn}}
\begin{document}
\maketitle
\begin{abstract}
Instructions such as ``return the object to where it was before its second move'' require a robot to identify a particular past state and make it an executable target. We present ESM-VLA, a hierarchical vision-language-action framework that connects event-linked spatial memory to manipulation. Its memory associates persistent object tracks with spatial versions before and after observed interactions. A constrained query resolver selects the designated version, a subtask binding preserves its interpretation as new events arrive, and a geometric compiler converts the reference into absolute or translation-relative action conditions. We evaluate this mechanism in object-identity-assisted single-arm simulation, separating scripted execution from an exploratory learned-policy study. On event-specific restoration, the event-linked variant achieves planar endpoint compliance in 40/40 trials, compared with 16/40 for an unindexed-snapshot variant. After a perturbation creates a new matching event, retained binding achieves 10/12 compliant endpoints, compared with 0/12 for re-resolution of the same parsed query. These results support explicit historical target grounding within the tested simulation setting; reliable learned execution remains an open component.
\end{abstract}


\CodeLinkHighlight

\section{Introduction}
Vision-language-action (VLA) models connect visual and linguistic knowledge to robot control. RT-2 demonstrates the transfer of web-scale knowledge to actions, while Open X-Embodiment, OpenVLA, and Octo expand the data and policy foundations for generalist manipulation.\scite{rt2,openx,openvla,octo} Flow-based policies further extend continuous control across diverse tasks and embodiments.\scite{pi0} These advances improve recognition and execution, but a history-dependent instruction introduces another decision: which past state should define the action target?

\begin{figure*}[t]
\centering
\includegraphics[width=\textwidth]{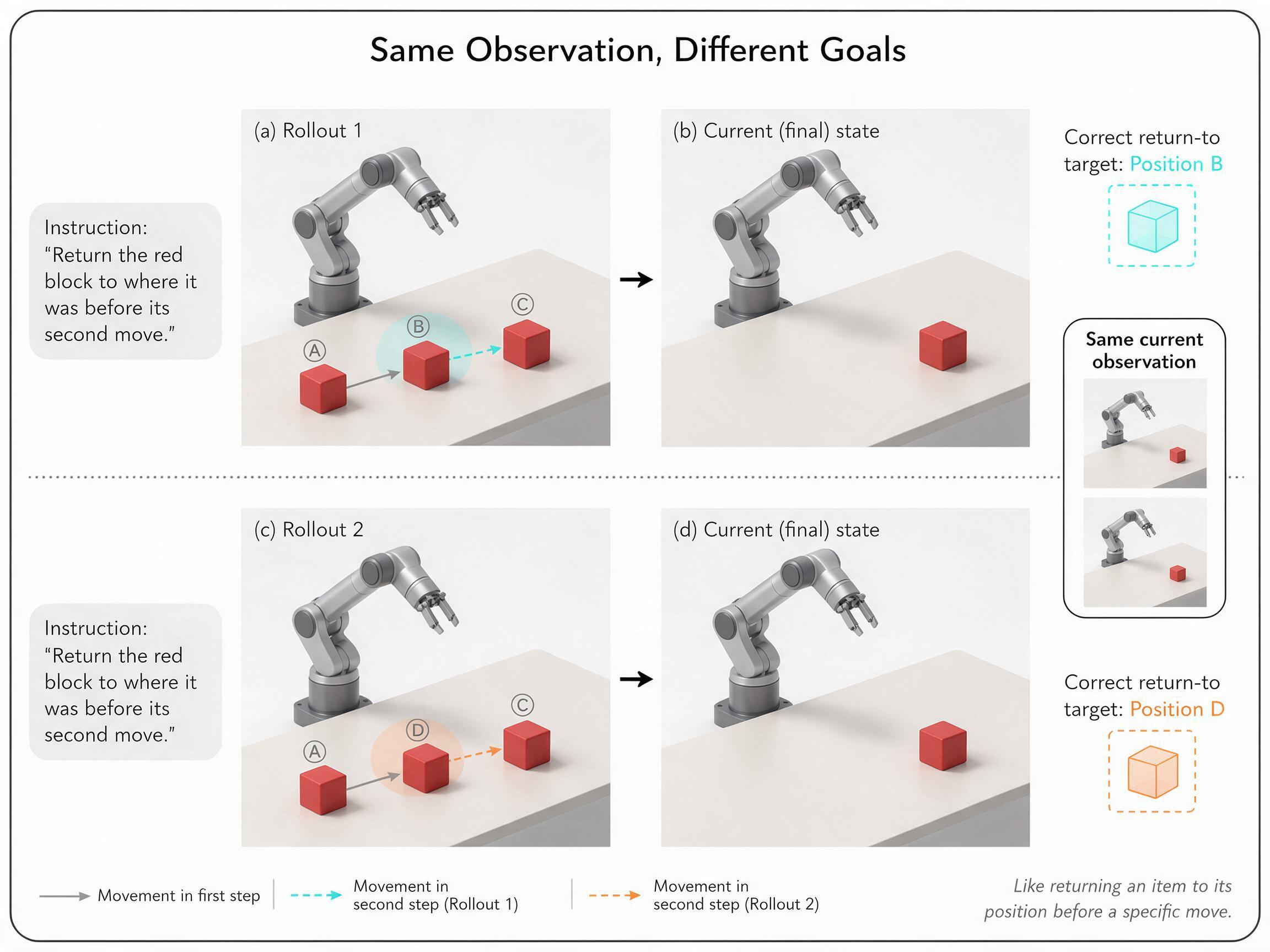}
\caption{Historical reference changes the required action. The same instruction and nominal current scene can designate B or D, depending on the preceding moves. This is a conceptual illustration; the robot renderings and target overlays are not experimental measurements or visible goal markers.}
\label{fig:motivation}
\end{figure*}

Consider an object moved from A to B and then to C. ``Return it to where it was before its second move'' refers to B, rather than the initial or current position. A second history, A to D to C, ends at the same nominal location but requires a different destination. Figure~\ref{fig:motivation} illustrates this ambiguity. More observations help only if the system can identify the relevant historical state and preserve its meaning while acting.

Temporal and memory-based policies already address parts of this problem. TraceVLA encodes visual traces; 4D-VLA integrates spatiotemporal information and cross-scene calibration; and MemoryVLA and SAM2Act introduce explicit memory mechanisms.\scite{tracevla,4dvla,memoryvla,sam2act} Hierarchical systems likewise separate semantic decisions from motor execution.\scite{rth,hirobot,hsc} Memory and hierarchy are therefore established ingredients. The narrower question studied here concerns an instruction-designated historical reference: how is it represented, selected, and carried into action without being silently replaced by a newer state?

We address this question through a traceable memory-to-action interface. Observed interaction events index pre- and post-event object versions. A semantic planner produces a structured query, and a deterministic resolver follows the corresponding event-to-version link. A binding fixes the selected reference for the active subtask. A geometric compiler then uses that reference to construct an executable target. New observations update the robot's estimate of the current scene without changing the historical event that defines the goal.

This distinction matters during execution. If a failed attempt creates another relocation event, resolving ``latest move'' again can change the destination even though the user's instruction has not changed. Binding prevents this reinterpretation. It also separates two roles often mixed in a memory buffer: current perception locates the object to manipulate, whereas a historical version supplies the destination. For a relative instruction, the historical displacement remains fixed while the current anchor position can legitimately change.

Our contribution is the explicit treatment of event-designated spatial references across three components: an event-linked object-version representation, subtask-level reference binding, and geometric target compilation. We instantiate this chain in simulation and examine historical target selection, reference preservation, and execution separately. The evaluation provides a mechanism study with a shared waypoint executor and a distinct diffusion-policy pilot. It does not establish a new pretrained generalist model or an end-to-end autonomous manipulation benchmark.

\section{Related Work}
\subsection{Generalist Policies and Action Generation}
RT-2, Open X-Embodiment, OpenVLA, and Octo study the transfer, sharing, and adaptation of robot experience.\scite{rt2,openx,openvla,octo} The $\pi_0$ model develops flow-based continuous action generation.\scite{pi0} Diffusion Policy generates action sequences through conditional denoising, and ACT predicts action chunks for fine-grained manipulation.\scite{diffusion,act} These choices affect execution independently of historical reasoning. We consequently distinguish the memory mechanism from its executor and report scripted and learned outcomes separately. None of these cited systems is evaluated as a reproduced baseline in our custom protocol.

\subsection{Spatial Representations and Memory}
PerAct and RVT use structured geometric representations for manipulation; 3D-VLA and SpatialVLA further connect spatial information with multimodal modeling and action prediction.\scite{peract,rvt,3dvla,spatialvla} TraceVLA adds visual motion traces, and 4D-VLA combines spatiotemporal observations with calibration to reduce ambiguity during pretraining.\scite{tracevla,4dvla} Our distinction from 4D-VLA is not the presence of history, but an explicit instruction-addressable object version whose provenance is retained during execution.

DAAAM constructs a spatially and temporally grounded scene representation for semantic description and retrieval.\scite{daaam} It motivates an object-centered memory interface, but the lightweight RGB-D implementation evaluated here does not run DAAAM's full reconstruction or description pipeline. MemoryVLA combines perceptual and cognitive memory, while SAM2Act+ extends manipulation with visual memory and memory-oriented evaluation.\scite{memoryvla,sam2act} These works establish the relevance of persistent information. We study the more specific conversion from an event-relative reference to a bound numerical action condition; we do not claim that event indexing alone is unprecedented.

\subsection{Hierarchy and Grounded Interfaces}
RT-H uses language to organize action hierarchies, and Hi Robot separates task-level reasoning from lower-level robot behavior.\scite{rth,hirobot} HSC-VLA couples scene-clearing decisions to bimanual execution in clutter.\scite{hsc} We adopt the separation of semantic planning and execution, without using its bimanual platform or claiming to reproduce its pretrained policy. SayPlan grounds plans in hierarchical scene graphs; VoxPoser composes spatial value maps; and ReKep represents manipulation through relational keypoint constraints.\scite{sayplan,voxposer,rekep} Numerical grounding is thus also established. Our interface adds the identity of the historical evidence supplying the geometry, together with a rule for preserving that identity when the scene changes.

\subsection{Evaluation of Historical Dependence}
LIBERO studies lifelong knowledge transfer, and CALVIN evaluates language-conditioned manipulation over long task chains.\scite{libero,calvin} Long duration, however, does not necessarily make a target dependent on history. SAM2Act's MemoryBench and RoboMME directly examine memory-related capabilities; RoboMME distinguishes temporal, spatial, object, and procedural memory.\scite{sam2act,robomme} These distinctions inform our task construction. Our results are scores on a separate ManiSkill protocol, not leaderboard results on any of these benchmarks.

\section{Method}
\subsection{Problem Formulation}
At time $t$, the robot receives $o_t=(I_t,D_t,s_t)$: RGB, registered depth, and measured robot state. The available history is $h_t=(o_{\leq t},a_{<t})$. Given instruction $\ell$, an executor predicts an action chunk $A_t\in\R^{H\times d_a}$. The target is history-dependent when $(o_t,\ell)$ alone does not identify the required destination.

\begin{figure*}[t]
\centering
\includegraphics[width=\textwidth]{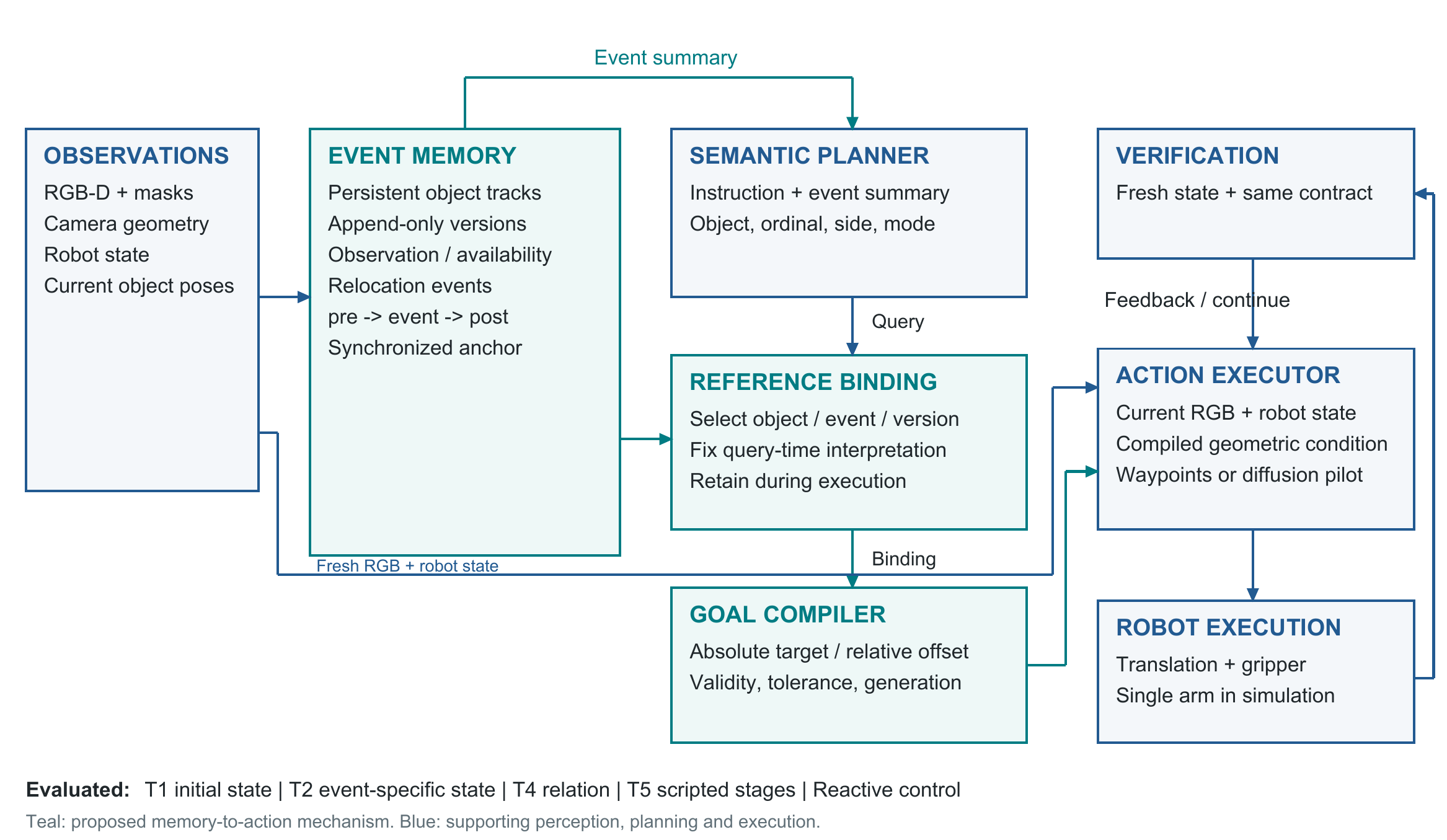}
\caption{Framework overview. Event-linked versions, reference binding, and geometric compilation form the proposed memory-to-action mechanism. Current observations also reach the executor directly. The mechanism study uses a waypoint executor; the learned pilot uses a conditional diffusion policy. The diagram separates these executors rather than implying that all reported trials use a learned VLA.}
\label{fig:overview}
\end{figure*}

Figure~\ref{fig:overview} summarizes the framework. A memory update operator $\mathcal U$, semantic planner $\pi_H$, resolver, and compiler connect available observations to the action condition:
\begin{equation}
\begin{aligned}
\mathcal M_t&=\mathcal U(\mathcal M_{t-1},o_t),\\
(z_j,q_j)&=\pi_H(\ell,\mathcal S(\mathcal M_{t_j^q})),\\
b_j&=\operatorname{Bind}(\Resolve(\mathcal M_{t_j^q},q_j),t_j^q),\\
A_t&\sim\pi_\theta(\cdot\mid I_t,s_t,z_j,g_j(t)).
\end{aligned}
\label{eq:overview}
\end{equation}
Here $j$ denotes the active subtask, $z_j$ a skill, $q_j$ a structured query, $t_j^q$ its initial resolution time, and $g_j$ the compiled geometric condition. The high-level component interprets the instruction; numerical targets are read from memory rather than generated by the language model. In the present implementation, the semantic model parses restoration queries. The multistage diagnostic uses a supplied stage sequence, rather than autonomous task decomposition.

\subsection{Event-Linked Object Versions}
The memory contains current tracks, an append-only version collection, and an event index:
\begin{equation}
\begin{aligned}
\mathcal M_t&=(\mathcal G_t,\mathcal V_t,\mathcal E_t),\\
v_i^k&=(i,k,\tau_i^k,\eta_i^k,\widehat p_i^k,c_i^k,\nu_i^k).
\end{aligned}
\label{eq:memory}
\end{equation}
A version records track identity $i$, object-local version index $k$, observation time $\tau$, availability time $\eta$, estimated position $\widehat p\in\R^3$, confidence $c$, and provenance $\nu$. A decision at $t$ may use only records with $\eta\leq t$. Positions use meters in the fixed base frame. The evaluated store includes confidence and provenance fields, although it does not implement a calibrated confidence-rejection policy.

An interaction connects its participants to versions on both sides of the event:
\begin{equation}
e_r=(r,\kappa_r,\mathcal O_r,t_r^s,t_r^e,\eta_r,\mathcal K_r^-,\mathcal K_r^+).
\label{eq:event}
\end{equation}
The fields denote event identifier, type, participants, start and end times, confirmation time, and pre/post version references. Confirmed versions remain available after the current scene changes. For a relative query, the resolver also retrieves the anchor version available at the selected reference time.

Our simulation front end back-projects valid depth inside renderer-provided instance regions. Frame-local mask labels are randomized, and a tracker associates observations through image overlap, position, and color cues. Persistent identities are tracker outputs. The event detector uses observable object displacement: movement exceeding 12 mm starts a candidate; two consecutive updates below 3.5 mm indicate settling; and a total displacement of at least 20 mm confirms a relocation. The implemented event vocabulary contains \texttt{relocate}. It does not infer a general taxonomy of pick, contact, or place events. Commands alone do not define the event boundaries used by retrieval.

\subsection{Constrained Retrieval and Binding}
The planner supplies a query
\begin{equation}
q_j=(\omega_j,\kappa_j,n_j,\xi_j,\sigma_j,h_j),
\label{eq:query}
\end{equation}
where $\omega_j$ identifies the object, $\kappa_j$ the event type, $n_j$ the ordinal, $\xi_j\in\{-,+\}$ the event side, $\sigma_j$ the absolute/relative mode, and $h_j$ an optional anchor. Matching events available at $t_j^q$ are ordered by start time and event identifier. A positive ordinal selects from the beginning; a negative ordinal selects from the end. The resolver follows the chosen pre/post pointer. Ambiguous objects, unavailable versions, and invalid ordinals yield an unresolved result.

Successful resolution creates a binding
\begin{equation}
\begin{aligned}
b_j&=(i_j,r_j,k_j,\xi_j,\sigma_j,h_j,k_j^h,t_j^q),\\
\operatorname{ref}(\mathcal C_j(t))&=b_j,\quad t\in\mathcal T_j.
\end{aligned}
\label{eq:binding}
\end{equation}
The anchor index $k_j^h$ is included when needed, and $\mathcal T_j$ is the subtask interval. The binding fixes the historical source of the goal through observation updates and execution attempts. Explicit cancellation or a changed instruction can create a new binding; an additional relocation event alone cannot.

\begin{figure*}[t]
\centering
\includegraphics[width=\textwidth]{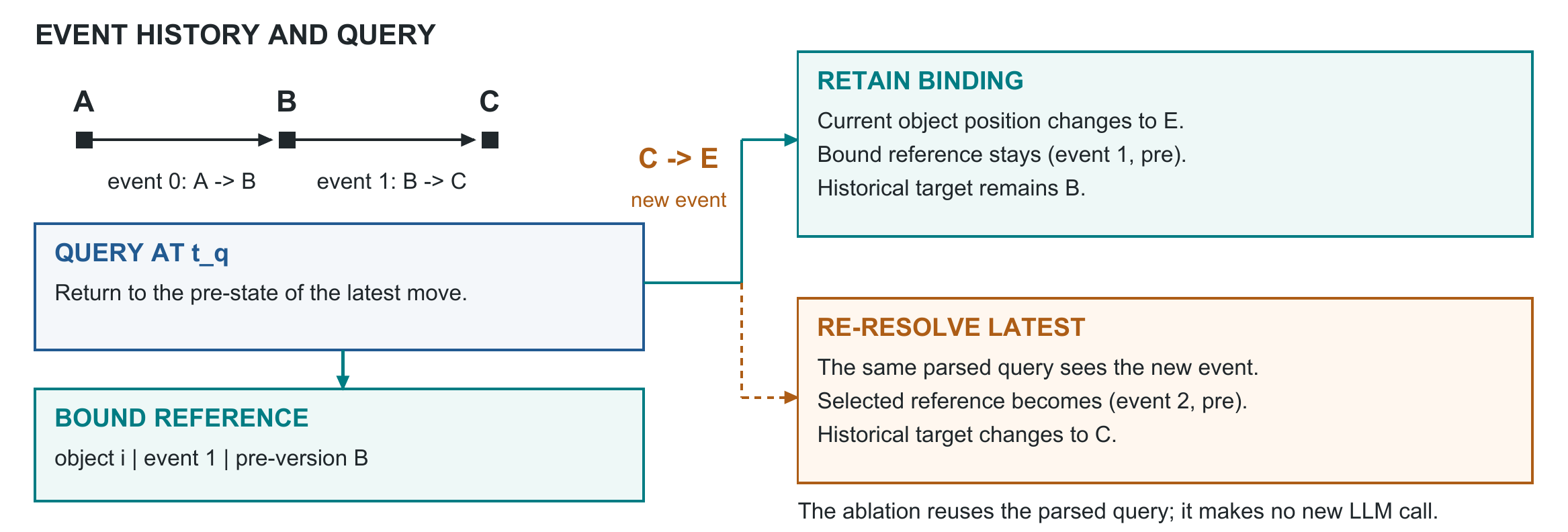}
\caption{Reference preservation under an expanding event history. A new event changes the answer to a newly evaluated ``latest'' query, but does not change the original instruction's reference. The controlled ablation reuses the same parsed query and varies whether the binding is retained; it does not make a second language-model call.}
\label{fig:binding}
\end{figure*}

Figure~\ref{fig:binding} shows why the query time matters. After A$\rightarrow$B$\rightarrow$C, ``before the latest move'' selects B. A later perturbation C$\rightarrow$E adds another event. Re-resolving the expression now selects C; retaining its original binding preserves B. This invariant preserves interpretation, not semantic correctness: an incorrectly parsed query can still be consistently bound to the wrong version.

\subsection{Geometric Goal Compilation}
The compiler maps the bound reference to a target:
\begin{equation}
\begin{aligned}
\Delta_j^{\mathrm{ref}}&=\widehat p_{i_j}^{k_j}-\widehat p_{h_j}^{k_j^h},\\
p_j^*(t)&=\begin{cases}
\widehat p_{i_j}^{k_j},&\sigma_j=\mathrm{absolute},\\
\widehat p_{h_j}(t)+\Delta_j^{\mathrm{ref}},&\sigma_j=\mathrm{relative}.
\end{cases}
\end{aligned}
\label{eq:goal}
\end{equation}
Absolute restoration fixes a historical base-frame position. Relative restoration fixes a historical displacement and uses the currently available anchor estimate. The relative relation is translation-only in the base frame; it does not implement an anchor-local relation under rotation. The simulator study does not include a moving-anchor closed-loop evaluation.

The goal contract contains the skill, object reference, target, optional displacement, validity, tolerance, and generation identifier. Invalid references cannot be compiled into valid goals in the event-linked path. A generation identifier distinguishes successive contracts; asynchronous action-queue invalidation is not evaluated here. The geometric representation begins with
\begin{equation}
\begin{aligned}
x_j(t)&=[\widehat p_{i_j}(t);p_j^*(t)-\widehat p_{i_j}(t);\Delta_j^{\mathrm{ref}}],\\
g_j(t)&=f_\phi([\Norm(x_j(t));m_j;\operatorname{onehot}(\sigma_j)]).
\end{aligned}
\label{eq:geometry}
\end{equation}
Masks $m_j$ distinguish unavailable values from valid zeros. The implementation uses fixed geometric scales, not fitted test-set normalization. The learned pilot additionally includes the target residual from the tool center point, its unit vector, distance, and log-distance. Its input is 19 numerical fields including two masks, plus a three-way mode indicator. Identifiers remain in the task manager and are not encoded as metric coordinates.

This contract describes an object-level goal rather than a collision-free motion. The shared waypoint executor derives approach, grasp, transport, and release motions from the estimated object state and target. The learned executor combines current RGB, robot state, and the condition embedding to predict translation increments and gripper commands. Neither executor changes the bound historical reference merely because the current object position changes.

\subsection{Learning and Execution Feedback}
The diffusion pilot follows conditional denoising.\scite{diffusion} For expert chunk $A^*$, noise level $u$, and Gaussian noise $\varepsilon$, the objective is
\begin{equation}
\mathcal L=\mathbb E\!\left[w_{\mathrm{phase}}\sum_{h,d}w_d
\left(\varepsilon_{h,d}-\varepsilon_\theta(\widetilde A_u,u,c_t)_{h,d}\right)^2\right],
\label{eq:loss}
\end{equation}
with $\widetilde A_u=\sqrt{\bar\alpha_u}A^*+\sqrt{1-\bar\alpha_u}\varepsilon$ and condition $c_t$ comprising visual, proprioceptive, and goal features. The implementation weights translation channels by 1.5, the gripper by 2, and samples from the last 30\% of a demonstration by a factor of 2.5. Action chunks have length 16. The pilot refreshes every two executed actions and uses temporal ensembling. Only complete chunks enter training.

Internal verification compares a fresh estimated object position to the same target and checks the executor's release flag. Its stability argument defaults to true in the released implementation; it is not an independently measured stability test. Internal verification and experimental scoring therefore remain separate. The present results cannot establish stable, released placement merely from a small endpoint error.

\section{Experiments}
\subsection{Questions and Setup}
We examine three questions: whether event-linked versions help select event-specific targets (RQ1), whether binding preserves those targets after a new event (RQ2), and whether numerical conditioning helps a learned executor once the query is supplied (RQ3). RQ1 and RQ2 use scripted execution to reduce the influence of policy training. RQ3 is a separate exploratory pilot.

The environment is a fixed-base Panda with a parallel gripper in ManiSkill 3/SAPIEN.\scite{maniskill} Four 4.5 cm colored cubes occupy the tabletop. A fixed external RGB-D camera provides $640\times480$ observations and instance masks; learned policies receive $96\times96$ RGB inputs. Synthetic depth noise has standard deviation 2.5 mm. Commands use \texttt{pd\_ee\_delta\_pose} at 20 Hz, with rotation increments fixed to zero. Reported runs use one RTX 4090 GPU; no physical robot is evaluated.

\begin{figure*}[t]
\centering
\includegraphics[width=\textwidth]{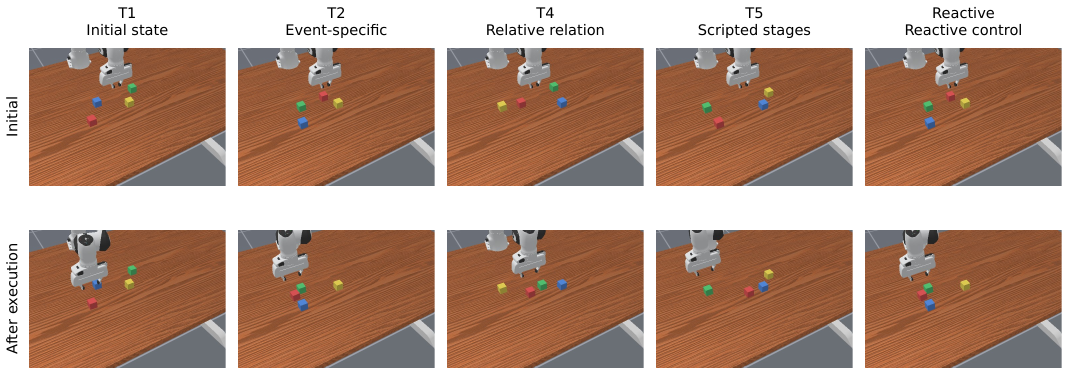}
\caption{Recorded simulator frames for the evaluated tasks: initial scenes above and post-execution scenes below. Images are representative examples from the supplied figure-generation runs, rather than a matched cross-method comparison. T5 uses a supplied stage sequence; the occlusion/identity task originally designated T3 was not run.}
\label{fig:scenes}
\end{figure*}

The main study has 115 conditions per method: T1 (10), T2 (40), T4 (40), T5 (15), and a reactive control (10), totaling 345 trials. T2 and T4 each contain 20 two-branch history groups. Separate S2-only layouts contribute 80 additional trials. The perturbation experiment contributes 12 conditions per binding rule, grouped into six histories. Figure~\ref{fig:scenes} shows recorded simulator frames.

\begin{table}[t]
\caption{Evaluated conditions and historical requirements.}
\label{tab:tasks}
\centering\small
\begin{tabularx}{\columnwidth}{@{}l r X@{}}
\toprule
Task & $N$/method & Required information \\
\midrule
T1 & 10 & Initial object position after relocation.\\
T2 & 40 & Pre/post state of an ordinal or latest move.\\
T4 & 40 & Historical object-to-anchor displacement.\\
T5 & 15 & Target transfer and obstacle restoration after scripted clearing.\\
Reactive & 10 & Current anchor and a specified offset; no history required.\\
\bottomrule
\end{tabularx}
\end{table}

T2 includes histories such as A$\rightarrow$B$\rightarrow$C and A$\rightarrow$D$\rightarrow$C. Their nominal final layouts match while historical targets differ. This is a property of the condition generator. Realized equality of RGB, robot state, and noise is not audited for every pair in the released records. In particular, environment reset seeds depend on the run identifier and Python's process hash, which can differ across methods. We therefore describe these as matched condition identifiers and intended layouts, rather than proven identical observations.

The experiments assist object identity: the runner supplies the annotated target object's color when selecting the executable track. Historical target coordinates are resolved separately, but object selection is not fully autonomous. Renderer instance regions also provide stronger segmentation than an unassisted vision system. These choices narrow the evaluation to spatial target grounding for an identified object.

\subsection{Comparisons and Scoring}
S0 gives the planner current-only context. S1 supplies unindexed snapshots sampled at a fixed stride with a 400-snapshot cap. S2 supplies an event summary and resolves pre/post version links. The methods share the RGB-D front end and waypoint executor, but planner prompts and retrieval interfaces differ. S1 is therefore a practical snapshot comparison, not a strict intervention on one isolated index. If S0 or S1 returns a current-state selection, the runner uses the current position. S2 leaves unresolved event queries invalid.

S1 and S2 also differ in their T4 interfaces: S1 selects an absolute snapshot position, whereas S2 can compile a historical relative displacement. Their T4 contrast combines retrieval and interface effects. T5 is a supplied two-stage execution diagnostic after scripted clearing. Its S1 and S2 restoration branches both invoke the event resolver. Equal T5 results consequently do not establish the comparative value of event indexing or language-based task scheduling.

For T1, T2, T4, the reactive task, and learned evaluation, the recorded outcome is planar endpoint compliance:
\begin{equation}
\begin{aligned}
E_n&=\|p_{n,xy}^{\mathrm{final}}-p_{n,xy}^{\mathrm{gt}}\|_2,\\
y_n&=\mathbf 1[E_n\leq0.035\ \mathrm{m}],\qquad
\mathrm{PC}=N^{-1}\sum_n y_n.
\end{aligned}
\label{eq:score}
\end{equation}
The evaluator uses simulator poses for this endpoint measurement. It does not require release, height, or post-release stability in the ordinary-task predicate. T5 requires each recorded stage to meet its planar threshold and release flag, evaluated immediately after that stage; joint final-state persistence is not rechecked. We retain those counts as a separate stage diagnostic. No five-family macro score is computed because T3 is absent.

All recorded trials remain in their respective denominators. We report endpoint medians over every recorded measurable endpoint, not only successful trials. For the T2 S2--S1 difference, a post hoc percentile cluster bootstrap resamples the 20 history groups jointly across methods (10,000 draws, seed 0). The interval is descriptive: prompt differences and unaudited realized pair matching limit a causal interpretation. A finite all-compliant sample is not evidence of zero population failure probability.

\subsection{Historical Target Grounding}
Table~\ref{tab:main} gives the audited main-study counts. On T2, S2 yields 40/40 compliant endpoints and S1 16/40, a difference of 60 percentage points with a descriptive 95\% cluster-bootstrap interval of 40--80 points. Median planar errors are 0.7 cm and 15.4 cm, respectively. S0 gives 0/40. This pattern supports the utility of an explicit event-to-version interface for the tested queries, while the comparison does not isolate its representation from all prompt and access differences.

\begin{table}[t]
\caption{Main study: compliant endpoints/trials. T5 instead reports completion of its recorded stage predicates.}
\label{tab:main}
\centering\small
\begin{tabular}{@{}lrrrrr@{}}
\toprule
Method & T1 & T2 & T4 & T5 & Reactive\\
\midrule
S0 & 0/10 & 0/40 & 0/40 & 0/15 & 9/10\\
S1 & 10/10 & 16/40 & 5/40 & 10/15 & 9/10\\
S2 & 10/10 & 40/40 & 25/40 & 10/15 & 9/10\\
\bottomrule
\end{tabular}
\end{table}

T1 is at ceiling for both historical variants and does not distinguish their event organization. On T4, S2 yields 25/40 compliant endpoints versus 5/40 for S1, with median errors of 2.4 and 11.7 cm. This contrast includes S2's relative-goal compiler and cannot be attributed solely to event indexing. The reactive control gives 9/10 for all methods; the sample is too small to establish equivalence. T5 gives the same 10/15 recorded stage completions for S1 and S2, consistent with their shared restoration path.

\begin{figure*}[t]
\centering
\includegraphics[width=\textwidth]{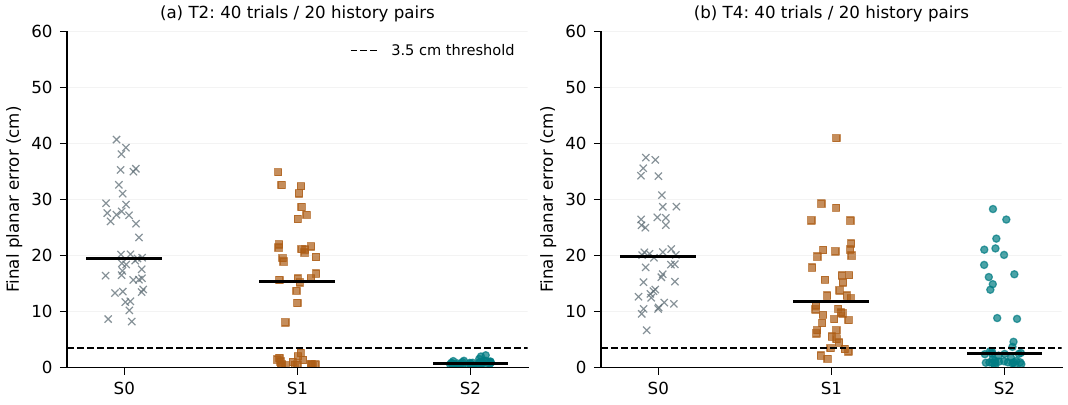}
\caption{Every recorded endpoint error on T2 and T4. Points represent trials (40 per method and task; 20 two-branch history groups). Horizontal marks show medians and the dashed line is the 3.5 cm threshold. Horizontal jitter only separates overlapping points. The plots use all recorded endpoints; color is redundant with marker shape and position.}
\label{fig:errors}
\end{figure*}

On the S2-only held-out layouts, T2 yields 36/40 compliant endpoints and T4 20/40, with median errors of 0.8 and 3.3 cm. These additional layouts show that performance is not confined to the main layouts. They do not verify a held-out improvement over S1, because no held-out S1 runs are available. Figure~\ref{fig:errors} displays all main-study T2 and T4 endpoint errors.

\subsection{Reference Preservation}
The perturbation experiment first parses an event-relative query and starts execution. A controlled displacement then creates a new relocation event. Both variants re-evaluate the same parsed query against the expanded event set; no additional language-model call is made. One retains the original binding and the other replaces it with the new resolution.

\begin{table}[t]
\caption{Binding diagnostic on 12 conditions (six history groups). Candidate-change flags and changes to the retained binding are different quantities.}
\label{tab:binding}
\centering\small
\begin{tabular}{@{}lrrr@{}}
\toprule
Rule & Compliant & \shortstack{Candidate\\differs} & \shortstack{Binding\\changes}\\
\midrule
Retain & 10/12 & 12/12 & 0/12\\
Re-resolve & 0/12 & 12/12 & 12/12\\
\bottomrule
\end{tabular}
\end{table}

Retaining the reference yields 10/12 compliant endpoints; re-resolution yields 0/12 (Table~\ref{tab:binding}). Median planar error is 0.7 versus 23.8 cm. The log field named \texttt{reference\_drift} is true in both variants because a new resolution differs from the original reference. It does not mean that the retained binding changed. Comparing the initial and final bound event identifiers confirms zero binding changes with retention and 12 with re-resolution. The result supports query-time reference preservation under the tested perturbation, without establishing general recovery from arbitrary disturbances.

\subsection{Exploratory Learned Interface}
The learned pilot uses a supplied structured query and the memory-resolved target; it does not test autonomous semantic parsing. Both variants receive the same demonstrated data and architecture family. L-Geo receives numerical fields, masks, and mode. L-Text serializes corresponding fields and uses a frozen hashed character-feature encoder with a fixed projection. This is not a pretrained language encoder. The two conditioning projectors have equal hidden/output dimensions but unequal input dimensions, so exact parameter matching is not established.

Two recorded datasets contain 640 demonstrations each: 7,497 complete chunks for full pick-and-place and 2,331 for reduced-horizon transport. The collector retains branch 0 of the generated T2 histories. Thus neither learned evaluation is a two-branch historical-disambiguation test. The reduced-horizon study starts from a scripted grasp, uses a ResNet-18 backbone with GroupNorm and spatial softmax, and trains for 4,000 updates. One training run per variant is recorded. Evaluation uses 20 shared branch-0 condition identifiers, 60 action steps, and fresh condition vectors at each two-action refresh.

\begin{table}[t]
\caption{Learned pilot: final planar compliance and median planar endpoint error. Reduced-horizon initialization includes a scripted grasp.}
\label{tab:learned}
\centering\small
\begin{tabular}{@{}llrr@{}}
\toprule
Setting & Interface & Compliant & Median (cm)\\
\midrule
Full horizon, CNN & L-Geo & 0/20 & 19.8\\
Full horizon, CNN & L-Text & 0/20 & 18.0\\
Reduced horizon & L-Geo & 9/20 & 3.6\\
Reduced horizon & L-Text & 1/20 & 19.7\\
\bottomrule
\end{tabular}
\end{table}

Neither full-horizon variant produces a compliant endpoint in 20 trials. Other recorded full-horizon CNN/ResNet variants likewise give 0/20, so this study does not answer whether the interface improves reliable full manipulation. In the reduced-horizon final variants, L-Geo gives 9/20 versus 1/20 for L-Text, with median errors of 3.6 versus 19.7 cm (Table~\ref{tab:learned}). An exploratory paired bootstrap over the 20 shared conditions gives a 95\% interval of 20--60 percentage points for the 40-point difference.

These results are provisional. The shortened horizon and final variants were selected after earlier failures, multiple configurations were explored, and no independent final selection set or multi-seed replication is documented. Python's built-in hash is used by the text encoder, without a recorded common process-hash seed, so train/evaluation feature consistency also needs verification. We therefore make no general claim that numerical conditioning outperforms language-conditioned VLA control. Existing counterfactual diagnostics additionally omit tool-center features present in rollout conditioning and cannot certify target sensitivity under the deployed input distribution.

\subsection{Cost and Reproducibility}
The released planner configuration uses a Qwen-compatible text API with served model identifier \texttt{qwen3.8-flash} and temperature 0. The identifier is reported as an endpoint configuration, without assuming a verified upstream checkpoint or that every record made a fresh model call.

The 345 main records identify 169 live planner results, 101 cache results, 45 staged results, and 30 direct-geometry results. The latter two categories are not language-model calls. Median recorded wall duration is 4.69 s overall: 4.14 s for S0, 4.77 s for S1, and 4.99 s for S2. These durations combine history preparation, perception, execution, and planning where applicable. They are not isolated inference latency. Learned records contain placeholder zero wall times and are excluded from runtime claims.

The local experimental artifacts contain code, JSON trial records, condition definitions, demonstration arrays, and checkpoints. Our audit recomputes counts and endpoint medians directly from the JSON records and records source hashes. It does not rerun the GPU simulator. A recorded preflight reports up to 1.6 cm planar back-projection error; its signed X-motion check also requires correction before stronger metric-control claims. \CodeAvailability

\section{Discussion}
\subsection{What the Evidence Supports}
The clearest result is that a historical action target should remain attached to the event originally designated by the instruction. The binding experiment changes the treatment of that reference while reusing the parsed query. It exposes a failure that more recent observations alone cannot fix: the scene estimate can improve while the instruction's meaning drifts. Binding protects the historical source; it does not require every numerical target to be constant, since a relative target can depend on a current anchor.

The T2 study also supports an explicit event-to-version interface in the tested system. Its interpretation is narrower than a claim of an isolated representation gain. Snapshot sampling, planner prompts, and permitted outputs differ. T4 further changes the target compiler. The experiments consequently demonstrate a working composition for historical spatial grounding, rather than proving that one component explains every observed improvement.

\subsection{Limits and Next Validation Steps}
The present study relies on renderer instance regions and assisted executable-object selection. It does not evaluate identity recovery through occlusion, broad object categories, rotating reference frames, or real hardware. T5 uses supplied stages, and ordinary-task scoring omits independently measured release and stability. These choices make the experiments useful for a mechanism pilot while limiting conclusions about autonomous VLA behavior.

A stronger evaluation should first remove annotated executable-object selection, audit matched observations and deterministic seeds, give snapshot and event variants the same geometric compiler and evidence budget, and rerun held-out comparisons. Complete placement should require a released object, acceptable height, and stability over a specified observation window. T5 should recheck all final predicates together. Learned-policy validation should use both history branches, a stable text encoder, separate model-selection conditions, and multiple training seeds. These are identifiable requirements for extending the evidence, rather than additional capabilities established by the current counts.

\section{Conclusion}
We presented ESM-VLA, a framework that represents event-linked object versions, binds instruction-designated historical references, and compiles them into geometric action conditions. In the evaluated simulation mechanism study, event-linked queries produced 40/40 compliant T2 endpoints versus 16/40 with unindexed snapshots; retaining a reference after a new event produced 10/12 versus 0/12 with re-resolution. The learned interface results remain exploratory. The current contribution is explicit historical target grounding and reference preservation, with reliable autonomous execution requiring further validation.

\section*{Acknowledgment and AI Tool Disclosure}
OpenAI Codex assisted manuscript drafting, code inspection, reference checking, and figure-layout scripting; the exact drafting-model version is not recorded. Jimeng AI was used for the conceptual artwork in Figure~\ref{fig:motivation}; its model version was not provided. Figures~\ref{fig:overview} and~\ref{fig:binding} are programmatically drawn schematics. Figure~\ref{fig:scenes} uses supplied simulator frames, and Figure~\ref{fig:errors} is generated from recorded trial values. Conceptual illustrations are distinguished from experimental evidence. Numerical results are recomputed from the supplied logs without synthesizing missing trials.

\section*{Author Disclosure}
Huan Liu serves as Chief Scientist at Zhilian Liyuan (Chongqing) Technology Co., Ltd. This work received no project or grant funding.
\IEEEtriggeratref{14}


\begin{thebibliography}{26}
\bibitem{rt2}
B. Zitkovich, T. Yu, S. Xu \textit{et al.}, ``RT-2: Vision-Language-Action Models Transfer Web Knowledge to Robotic Control,'' in Conference on Robot Learning, PMLR vol. 229, pp. 2165--2183, 2023. \href{https://proceedings.mlr.press/v229/zitkovich23a.html}{[Online source]}.

\bibitem{openx}
Open X-Embodiment Collaboration, ``Open X-Embodiment: Robotic Learning Datasets and RT-X Models,'' arXiv preprint arXiv:2310.08864, 2023. \href{https://arxiv.org/abs/2310.08864}{[Online source]}.

\bibitem{openvla}
M. J. Kim, K. Pertsch, S. Karamcheti \textit{et al.}, ``OpenVLA: An Open-Source Vision-Language-Action Model,'' in Conference on Robot Learning, PMLR vol. 270, pp. 2679--2713, 2025. \href{https://proceedings.mlr.press/v270/kim25c.html}{[Online source]}.

\bibitem{octo}
D. Ghosh, H. R. Walke, K. Pertsch \textit{et al.}, ``Octo: An Open-Source Generalist Robot Policy,'' in Robotics: Science and Systems XX, 2024. \href{https://doi.org/10.15607/RSS.2024.XX.090}{doi: 10.15607/RSS.2024.XX.090}.

\bibitem{pi0}
K. Black, N. Brown, D. Driess \textit{et al.}, ``$\pi_0$: A Vision-Language-Action Flow Model for General Robot Control,'' in Robotics: Science and Systems XXI, 2025. \href{https://doi.org/10.15607/RSS.2025.XXI.010}{doi: 10.15607/RSS.2025.XXI.010}.

\bibitem{diffusion}
C. Chi, S. Feng, Y. Du \textit{et al.}, ``Diffusion Policy: Visuomotor Policy Learning via Action Diffusion,'' in Robotics: Science and Systems XIX, 2023. \href{https://doi.org/10.15607/RSS.2023.XIX.026}{doi: 10.15607/RSS.2023.XIX.026}.

\bibitem{act}
T. Z. Zhao, V. Kumar, S. Levine, and C. Finn, ``Learning Fine-Grained Bimanual Manipulation with Low-Cost Hardware,'' in Robotics: Science and Systems XIX, 2023. \href{https://doi.org/10.15607/RSS.2023.XIX.016}{doi: 10.15607/RSS.2023.XIX.016}.

\bibitem{tracevla}
R. Zheng, Y. Liang, S. Huang \textit{et al.}, ``TraceVLA: Visual Trace Prompting Enhances Spatial-Temporal Awareness for Generalist Robotic Policies,'' in International Conference on Learning Representations, pp. 54277--54296, 2025. \href{https://proceedings.iclr.cc/paper_files/paper/2025/hash/8667f264f88c7938a73a53ab01eb1327-Abstract-Conference.html}{[Online source]}.

\bibitem{4dvla}
J. Zhang, Y. Chen, Y. Xu \textit{et al.}, ``4D-VLA:  Spatiotemporal Vision-Language-Action Pretraining with Cross-Scene Calibration,'' in Advances in Neural Information Processing Systems, vol. 38, pp. 33914--33937, 2025. \href{https://doi.org/10.52202/085713-1139}{doi: 10.52202/085713-1139}.

\bibitem{memoryvla}
H. Shi, B. Xie, Y. Liu \textit{et al.}, ``MemoryVLA: Perceptual-Cognitive Memory in Vision-Language-Action Models for Robotic Manipulation,'' arXiv preprint arXiv:2508.19236, 2025. \href{https://arxiv.org/abs/2508.19236}{[Online source]}.

\bibitem{sam2act}
H. Fang, M. Grotz, W. Pumacay \textit{et al.}, ``SAM2Act: Integrating Visual Foundation Model with A Memory Architecture for Robotic Manipulation,'' in International Conference on Machine Learning, PMLR vol. 267, pp. 15925--15942, 2025. \href{https://proceedings.mlr.press/v267/fang25c.html}{[Online source]}.

\bibitem{rth}
S. Belkhale, T. Ding, T. Xiao \textit{et al.}, ``RT-H: Action Hierarchies using Language,'' in Robotics: Science and Systems XX, 2024. \href{https://doi.org/10.15607/RSS.2024.XX.049}{doi: 10.15607/RSS.2024.XX.049}.

\bibitem{hirobot}
L. X. Shi, B. Ichter, M. R. Equi \textit{et al.}, ``Hi Robot: Open-Ended Instruction Following with Hierarchical Vision-Language-Action Models,'' in International Conference on Machine Learning, PMLR vol. 267, pp. 54919--54933, 2025. \href{https://proceedings.mlr.press/v267/shi25d.html}{[Online source]}.

\bibitem{hsc}
Z. Liu, X. Ning, Z. Hu, X. Xie, Y. Liu, and Z. Pu, ``HSC-VLA: Hierarchical Scene-Clearing for Robust Bimanual Manipulation in Dense Clutter,'' arXiv preprint arXiv:2603.07484, 2026. \href{https://arxiv.org/abs/2603.07484}{[Online source]}.

\bibitem{peract}
M. Shridhar, L. Manuelli, and D. Fox, ``Perceiver-Actor: A Multi-Task Transformer for Robotic Manipulation,'' in Conference on Robot Learning, PMLR vol. 205, pp. 785--799, 2023. \href{https://proceedings.mlr.press/v205/shridhar23a.html}{[Online source]}.

\bibitem{rvt}
A. Goyal, J. Xu, Y. Guo, V. Blukis, Y. Chao, and D. Fox, ``RVT: Robotic View Transformer for 3D Object Manipulation,'' in Conference on Robot Learning, PMLR vol. 229, pp. 694--710, 2023. \href{https://proceedings.mlr.press/v229/goyal23a.html}{[Online source]}.

\bibitem{3dvla}
H. Zhen, X. Qiu, P. Chen \textit{et al.}, ``3D-VLA: A 3D Vision-Language-Action Generative World Model,'' in International Conference on Machine Learning, PMLR vol. 235, pp. 61229--61245, 2024. \href{https://proceedings.mlr.press/v235/zhen24a.html}{[Online source]}.

\bibitem{spatialvla}
D. Qu, H. Song, Q. Chen \textit{et al.}, ``SpatialVLA: Exploring Spatial Representations for Visual-Language-Action Models,'' in Robotics: Science and Systems XXI, 2025. \href{https://doi.org/10.15607/RSS.2025.XXI.011}{doi: 10.15607/RSS.2025.XXI.011}.

\bibitem{daaam}
N. Gorlo, L. Schmid, and L. Carlone, ``Describe Anything Anywhere At Any Moment,'' arXiv preprint arXiv:2512.00565, 2025. \href{https://arxiv.org/abs/2512.00565}{[Online source]}.

\bibitem{sayplan}
K. Rana, J. Haviland, S. Garg, J. Abou-Chakra, I. Reid, and N. Suenderhauf, ``SayPlan: Grounding Large Language Models using 3D Scene Graphs for Scalable Robot Task Planning,'' in Conference on Robot Learning, PMLR vol. 229, pp. 23--72, 2023. \href{https://proceedings.mlr.press/v229/rana23a.html}{[Online source]}.

\bibitem{voxposer}
W. Huang, C. Wang, R. Zhang, Y. Li, J. Wu, and L. Fei-Fei, ``VoxPoser: Composable 3D Value Maps for Robotic Manipulation with Language Models,'' in Conference on Robot Learning, PMLR vol. 229, pp. 540--562, 2023. \href{https://proceedings.mlr.press/v229/huang23b.html}{[Online source]}.

\bibitem{rekep}
W. Huang, C. Wang, Y. Li, R. Zhang, and L. Fei-Fei, ``ReKep: Spatio-Temporal Reasoning of Relational Keypoint Constraints for Robotic Manipulation,'' in Conference on Robot Learning, PMLR vol. 270, pp. 4573--4602, 2025. \href{https://proceedings.mlr.press/v270/huang25g.html}{[Online source]}.

\bibitem{libero}
B. Liu, Y. Zhu, C. Gao \textit{et al.}, ``LIBERO: Benchmarking Knowledge Transfer for Lifelong Robot Learning,'' arXiv preprint arXiv:2306.03310, 2023. \href{https://arxiv.org/abs/2306.03310}{[Online source]}.

\bibitem{calvin}
O. Mees, L. Hermann, E. Rosete-Beas, and W. Burgard, ``CALVIN: A Benchmark for Language-Conditioned Policy Learning for Long-Horizon Robot Manipulation Tasks,'' arXiv preprint arXiv:2112.03227, 2021. \href{https://arxiv.org/abs/2112.03227}{[Online source]}.

\bibitem{robomme}
Y. Dai, H. Fu, J. Lee \textit{et al.}, ``RoboMME: Benchmarking and Understanding Memory for Robotic Generalist Policies,'' in International Conference on Machine Learning, PMLR vol. 306, pp. 22396--22450, 2026. \href{https://proceedings.mlr.press/v306/dai26c.html}{[Online source]}.

\bibitem{maniskill}
S. Tao, F. Xiang, A. Shukla \textit{et al.}, ``ManiSkill3: GPU Parallelized Robotics Simulation and Rendering for Generalizable Embodied AI,'' arXiv preprint arXiv:2410.00425, 2024. \href{https://arxiv.org/abs/2410.00425}{[Online source]}.
\end{thebibliography}
\end{document}